\documentclass[runningheads]{comsis2}

\def\journalissue{Computer Science and Information Systems 00(0):0000--0000}
\def\paperidnum{https://doi.org/10.2298/CSIS123456789X}
\usepackage{amssymb}
\usepackage{amsmath}
\usepackage{amssymb} 
\usepackage{array}
\usepackage{booktabs}
\usepackage{tikz}
\usepackage{url}
\usepackage{svg}
\usepackage{tabularx}
\usepackage{comment}
\usepackage{graphicx}
\usepackage[numbers,sort&compress]{natbib}
\usepackage{cleveref}
\usepackage{multirow}
\usepackage{makecell}
\usetikzlibrary{shapes.geometric, shapes.symbols, arrows.meta, positioning, fit, calc, decorations.pathmorphing, shadows, backgrounds}

\long\def\revone#1{#1}
\long\def\revtwo#1{#1}

\newtheorem{exmp}{Example}

\title{From Mentoring to Co-Creation: Research Visions for Trustworthy Data \& AI Pipelines from the ADBIS 2025 Doctoral Consortium School\footnote{This is an extended paper from ADBIS 2025.}}

\titlerunning{From Mentoring to Co-Creation at ADBIS 2025 DCS}

\author{
Luis Filipe Campos Cardoso\inst{1} \and
Bingxiang Chen\inst{2} \and
Pedro Natanael Firmino da Silva\inst{3} \and
Enrico Gallinucci\inst{4}$^{,}$\thanks{Corresponding author. Email: enrico.gallinucci@unibo.it} \and
Paolo Giordano\inst{5} \and
Achraf Hmimou\inst{6} \and
Lena John\inst{7} \and
Tommaso Ruga\inst{8} \and
Maja Schneider\inst{9} \and
Guillaume Tejedor Y Dominguez\inst{10} \and
Genoveva Vargas-Solar\inst{11}
}

\authorrunning{
Luis Filipe Campos Cardoso et al.
}

\institute{
University of Brasilia, Brazil\\
\email{luisfilipe.tec@gmail.com}
\and
Tampere University, Finland\\
\email{bingxiang.chen@tuni.fi}
\and
University of Pernambuco, Brazil\\
\email{pnfs@ecomp.poli.br}
\and
University of Bologna, Italy\\
\email{enrico.gallinucci@unibo.it}
\and
University of Turin, Italy\\
\email{paolo.giordano494@edu.unito.it}
\and
Universitat Politecnica de Catalunya, Spain\\
\email{achraf.hmimou@upc.edu}
\and
TIB-Leibniz Information Centre for Science and Technology, Germany\\
\email{lena.john@tib.eu}
\and
University of Calabria, Italy\\
\email{tommaso.ruga@dimes.unical.it}
\and
Leipzig University \& Center for Scalable Data Analytics and Artificial Intelligence (ScaDS.AI) Dresden/Leipzig, Germany\\
\email{mschneider@informatik.uni-leipzig.de}
\and
University of Tours, France\\
\email{guillaume.tejedor@univ-tours.fr}
\and
CNRS, Univ Lyon, INSA Lyon, UCBL, LIRIS, UMR5205, France\\
\email{genoveva.vargas-solar@cnrs.fr}
}

\begin{document}

\maketitle

\begin{abstract}
This paper reports on the ADBIS 2025 Doctoral Consortium School (DCS), a mentor-supported and collaboration-oriented format that rethinks traditional doctoral consortia through collective problem framing, interdisciplinary exchange, and community building. Its methodology supports the agile identification of timely research challenges and the co-construction of research proposals around a common topic defined by the participants. Structured group work enabled participants to align vocabularies, surface methodological assumptions, negotiate perspectives, and develop shared research visions.

The main contributions are the DCS collaborative methodology, TEmporal Multi-source
Processing for Unified Semantics (TEMPUS), a bias-aware clinical data error-detection agent, and a policy-aware governance layer for federated learning. Together, these contributions promote a view of trustworthy data and AI systems as auditable sociotechnical pipelines integrating data quality, fairness, privacy, human oversight, and governance. The DCS also illustrates the feasibility of research co-construction within an intersectionally and multidimensionally diverse group spanning institutions, disciplinary and educational backgrounds, graduate-study levels, working cultures, gender, and research experience.

\vspace{6pt}\textbf{Keywords:} Trustworthy data, AI pipelines, 
temporal knowledge graphs, retrieval-augmented generation, bias-aware data quality auditing, policy-aware federated learning governance.
\end{abstract}


%
%




\section{Introduction}

Doctoral consortia have long played a central role in research conferences, offering early-stage researchers the opportunity to present their work, receive feedback from senior scholars, and engage with a broader research community. Traditionally, however, such events focus primarily on individual projects and one-to-one mentoring, with limited emphasis on structured collaboration among participants or on the co-creation of shared research visions. In rapidly evolving and increasingly interdisciplinary fields such as data management, artificial intelligence, and information systems, there is a growing need for formats that go beyond individual feedback and actively foster collaboration, cross-fertilization of expertise, and collective vision building.

\revone{Research on interdisciplinary and team science suggests that disciplinary diversity can broaden the repertoire of concepts, methods, and forms of expertise available to a group, but that diversity alone does not guarantee effective collaboration. Its benefits depend on deliberate mechanisms for knowledge integration, the construction of shared mental models and vocabularies, explicit coordination practices, and an environment in which participants can question assumptions, expose uncertainty, and contribute without fear of interpersonal sanction~\cite{NRC2015TeamScience,Edmondson1999PsychologicalSafety}. These conditions are particularly important when participants occupy different disciplinary, institutional, or career positions, since collaboration otherwise risks reproducing epistemic hierarchies rather than exploiting heterogeneity as a source of collective learning. 
Research on doctoral mentoring similarly characterizes mentoring as more than technical supervision: it encompasses intellectual scaffolding, access to disciplinary and research communities, professional and scholarly socialization, and a progressive transfer of responsibility that enables doctoral researchers to develop autonomy and an independent scholarly identity~\cite{NASEM2019Mentorship,Gardner2007Socialization}. From a critical-pedagogical perspective, this progression toward autonomy also calls for mentoring relationships that are dialogical rather than merely transmissive. Paulo Freire’s conception of education as a process of dialogue and co-construction challenges the ``banking’’ model in which knowledge flows unidirectionally from an authoritative expert to a passive learner~\cite{Freire1970Pedagogy}. Similarly, Bell Hooks’ engaged pedagogy emphasizes participation, voice, critical reflection, and the creation of learning spaces in which different experiences and forms of knowledge can legitimately enter the intellectual process~\cite{hooks1994Teaching,hooks2003TeachingCommunity}. Taken together, these perspectives suggest that facilitative mentoring in heterogeneous research groups should not aim simply to resolve disciplinary differences or transmit expert knowledge, but to create the conditions under which participants can negotiate meanings, challenge assumptions, contribute situated expertise, and progressively assume intellectual ownership of a collective research product.}

\revone{These findings motivate examining a consortium format in which heterogeneous participants work toward a shared output under facilitative mentoring. Such a format can be understood as a temporary epistemic community in which interdisciplinarity is actively produced through dialogue, translation, negotiation, and iterative synthesis rather than assumed to arise automatically from the co-presence of multiple disciplines. It also provides an opportunity to examine whether facilitative mentoring can simultaneously support knowledge integration and researcher independence: mentors can provide structure and intellectual scaffolding while preserving space for participants to contest propositions, introduce alternative conceptual frames, and shape the resulting collective output. In this sense, the consortium becomes not only an organizational arrangement for collaboration, but also a pedagogical setting in which shared knowledge is constructed through participation and negotiated authority.}

The Doctoral Consortium School (DCS) co-located with ADBIS 2025 was designed with this goal in mind. Rather than treating doctoral and master's students as isolated contributors, the DCS introduced an innovative, collaborative framework in which 17 participants with heterogeneous backgrounds and research interests worked together in mixed groups. 
\revtwo{Here, ``heterogeneous'' refers specifically to variation in disciplinary or technical expertise, academic career stage, institutional and national background, and gender. Section~\ref{sec:dcs} describes the participant composition, team-formation criteria, and mentors' relevant expertise.}
Within the groups, students were encouraged to share their individual expertise, identify common research challenges, and jointly develop interleaved and forward-looking research proposals. This process was supported by mentoring from senior researchers, as well as by targeted keynotes and DCS-exclusive talks that broadened participants’ perspectives and exposed them to emerging research directions. The broader conference environment further enabled interaction through poster sessions and informal discussions, allowing ideas developed during the DCS to be refined and contextualized within the wider ADBIS community.

This paper presents an experience and vision report on the ADBIS 2025 DCS. Its contributions are twofold. First, it documents and reflects on the design and execution of the DCS, highlighting its collaborative structure, activities, and documented outputs, and discussing its intended support for knowledge exchange, peer learning, and research maturation. Second, it presents the research visions developed by three of the four student groups formed during the DCS.

\revone{The DCS is reported as an experiential case rather than as a controlled evaluation. The paper therefore carefully distinguishes between documented outputs, participant perceptions, and potential longer-term effects. Unless supported by systematic survey, interview, or observational data, claims concerning learning, inspiration, sense of belonging, or career impact are treated as hypotheses, participant-reported perceptions, or organizer observations rather than as empirically demonstrated outcomes. Nevertheless, the production of concrete research solutions and, ultimately, a collectively authored scientific paper constitutes tangible evidence that the experience achieved one of its central objectives: enabling a diverse group of participants to co-construct research. These outputs demonstrate the feasibility of organizing heterogeneous participants as a complex collaborative community in which disciplinary perspectives, expertise, and individual contributions are negotiated and progressively integrated into a coherent scientific result suitable for dissemination in a peer-reviewed journal. In this sense, the DCS provides evidence not necessarily of measurable individual learning outcomes, but of the capacity of a deliberately facilitated diverse community to transform collective interaction into concrete and publishable research outputs.}

\revone{The connection between the collaborative format and the three Large Language Models (LLM) related visions is procedural rather than causal. Participants contributed complementary expertise in data management, knowledge representation, machine learning, governance, and application domains, while the collaborative process required these perspectives to be articulated, negotiated, and integrated into shared research propositions. Accordingly, LLMs emerge in the resulting visions not as an educational intervention whose effects were experimentally assessed through the DCS, but as technical components whose outputs must be grounded in reliable data and knowledge, validated against domain and task requirements, governed through explicit accountability mechanisms, and, where appropriate, combined with meaningful human oversight. The DCS therefore provides evidence of how an interdisciplinary collaborative process can frame and problematize the role of LLMs within broader socio-technical systems, rather than evidence of any causal effect of LLM use on participant learning or collaboration.}

Across the three research visions presented in this paper, a shared objective is to make data-intensive systems more adaptive and trustworthy by combining automation with explicit mechanisms for validation, governance, and accountability. 
The first vision, 
addresses clinical data quality by proposing a bias-aware, record-centric error detection agent grounded through Retrieval-Augmented Generation, producing structured explanations that enable auditing error distribution and corrections across patient subgroups and sites.
The second vision 
focuses on privacy-preserving learning in health contexts, where federated learning alone remains vulnerable to re-identification and membership inference risks; it argues for a policy-based governance layer that operationalizes privacy and security constraints throughout training and collaboration. Together, these projects position our research agenda around end-to-end pipelines where time, quality, fairness, and privacy are treated as first-class design dimensions rather than afterthoughts.
The third vision, TEmporal Multi-source
Processing for Unified Semantics
(TEMPUS), tackles the difficulty of building and maintaining Temporal Knowledge Graphs from heterogeneous, largely unstructured sources by orchestrating LLM-assisted extraction with normalization/cleaning, temporal annotation, and systematic human-in-the-loop validation to keep intermediate artifacts inspectable and correctable. 

Although the groups addressed different research problems and applications, all visions are presented using a common structure that articulates: (i) the core research problem, (ii) limitations of the current state of the art, and (iii) an overview of the envisioned framework, including its anticipated advantages and open challenges. This shared structure emphasizes the coherence of the DCS outcomes while showcasing the diversity of perspectives and ideas that emerged from the collaborative process.


The remainder of the paper is organized as follows. Section~\ref{sec:dcs} describes the Doctoral Consortium School in detail, including its format, activities, participant composition, and overall outcomes. Sections \ref{sec:biasrag}, \ref{sec:fl}, and \ref{sec:tempus} present the research visions developed by three of the student groups, each focusing on a distinct problem area while following a common conceptual template. Section \ref{sec:lessons} discusses practical lessons from the co-construction process, the methodological and empirical limitations of the 2025 edition, and the proposed mixed-method and longitudinal evaluation strategy for future DCS editions. Finally, Section \ref{sec:conclusions} concludes the paper.

\section{The Doctoral Consortium School}
\label{sec:dcs}

The DCS at ADBIS 2025 was conceived as an intensive, multi-day event aimed at fostering collaboration, mentoring, and collective vision building among early-stage researchers. It brought together 17 master’s and PhD students from institutions across Europe, Asia, and South America, covering a broad spectrum of research topics in data management, knowledge representation, fairness-aware intelligent systems, large-scale data processing, and data-driven applications in healthcare and public administration. The diversity of participants stimulated interdisciplinary exchange and exposed students to perspectives beyond their immediate research focus.

\revtwo{The cohort comprised one master’s student and sixteen doctoral students: six in their first year, five in their second year, and five in their third year. Participants represented 14 institutions and 8 countries. Their research backgrounds covered responsible AI, intelligent data management, data governance, graph and temporal data systems, public-sector and biomedical applications, and next-generation AI hardware. Geographically, the cohort was predominantly Europe-centered, with 9 of the 13 participants for whom country information was available affiliated with, or coming from, European countries. Spain was the most represented country, with three participants. Latin America was represented by Brazil, with two participants, both of whom explicitly referred to underrepresentation. Asia was represented by China, also with two participants. These data provide context for understanding the composition of the teams and the nature of the outputs; they are not used to claim that diversity, in itself, caused a specific outcome.}

\subsection{Format and Organization}
Unlike traditional doctoral consortia that primarily revolve around individual paper presentations, the DCS adopted a group-oriented and process-driven format. Participants were intentionally organized into heterogeneous groups, carefully balancing the differences in research expertise, academic career stage, national background, and gender. The central task assigned to each group was to collaboratively identify a research problem of shared interest and to develop an innovative, integrated research vision that could not have emerged from any single participant alone.

\revone{Before the event, the organizers collected application materials, research summaries, and self-reported expertise. During the first sessions, they also organized informal and horizontal activities to create a confident and collaborative environment before proposing the teams. These activities included interaction moments, get-together exercises, drawing-based reflection, and discussions about personal expectations, research trajectories, and professional careers. This preliminary work was intended to make participants more comfortable with one another, reduce hierarchical distance, and support open exchange across different backgrounds.}
%

%
\revone{On this basis, the organizers formed four teams (three groups of four participants and one group of five) by considering participants' research topics and methods, career stage, institutional and national background, gender, and the other intersectional dimensions described above. The allocation sought within-team variation along more than one dimension, rather than grouping students exclusively by topic or expertise. Students were not assigned passively: they could express preferences, comment on the proposed composition, and request changes. Mentoring was likewise conceived as part of the broader collective dynamic, with some mentors contributing to cross-team discussions and interacting with different groups rather than operating only within a strictly isolated group setting. Thus, ``mixed'' refers to an organizer-designed but participatory allocation process informed by multiple intersecting dimensions of diversity, rather than to random assignment.}

\revtwo{The three teams whose projects are reported in this paper were composed as follows: (i) the bias-aware clinical-data team comprised four participants;
(ii) the policy-governed federated-learning team comprised four participants;
(iii) the TEMPUS team comprised three participants.
These numbers correspond to the participants who continued developing the respective projects and contributed to the resulting paper sections; during the DCS itself, the initial group configuration consisted of three groups of four participants and one group of five.}
Each group received support from a senior mentor, who provided guidance throughout the process. Mentors played a facilitative role, helping students to refine problem formulations, critically assess existing literature, and articulate feasible yet ambitious research directions, while leaving intellectual ownership firmly with the students. This mentoring model encouraged open discussion, constructive critique, and iterative refinement of ideas.

\revone{Mentoring during the DCS was organized as an embedded component of the \emph{Research Innovation Sprint}. Four senior mentors (Nicolas Travers, ESILV Engineering School; Patrick Marcel, University of Orléans; Javier-Alfonso Espinosa-Oviedo, University Lyon 1; and Barbara Catania, University of Genoa) were assigned to the four participant groups. In this paper, the term {\it senior mentor} refers to an established researcher with substantial experience in data management and related areas, together with experience in research supervision, collaborative research, and the development and assessment of scientific projects. The mentors brought complementary expertise spanning distributed and graph databases, information retrieval and recommendation, data warehousing and OLAP, exploratory data analysis, data mining and personalization, distributed data-management services, query processing and optimization, spatial and Web data management, and advanced database systems. \\
The mentoring session started with a 15-minute plenary discussion on how to conduct state-of-the-art research. Each mentor was then assigned to one group and accompanied it through a sequence of progressively focused activities: 15 minutes for participants to introduce themselves and present their emerging topic; 25 minutes for investigating the state of the art with the mentor; 25 minutes for developing, challenging, or pivoting the research idea in light of that analysis; and 15 minutes for preparing the slides to be presented during the final DCS session. When a group had consolidated a sufficiently promising research proposition, its presentation focused on that proposal; otherwise, participants were encouraged to report and reflect on the overall collaborative experience and on the directions explored during the DCS. \\
The mentors acted as facilitators rather than as topic setters or project leaders. Their role was to question assumptions, help teams identify relevant literature and related work, challenge novelty, feasibility, methodology, and prospective evaluation plans, and encourage participants to reconsider or pivot ideas when necessary. Intellectual ownership of the projects remained with the participants, and the topics emerged from the negotiation of interests, backgrounds, and expertise within each group. This organization provided structured research scaffolding while preserving the participant-driven character of the sprint, enabling teams to move from an initial shared interest toward a more clearly positioned and defensible research proposition.}

\subsection{Activities}
The DCS combined collaborative group work with structured learning and dissemination activities. Dedicated working sessions allowed groups to brainstorm ideas, align on terminology and assumptions, and progressively shape their research visions. These sessions were interleaved with keynote lectures and DCS-dedicated talks delivered by established researchers, which addressed both technical topics and broader methodological or career-oriented issues. These talks served both as inspiration and as a means to broaden participants’ understanding of current and emerging challenges in the field.

\revone{Besides technical and methodological courses, the DCS included a four-day \emph{Research Innovation Sprint}, in which participants worked in diverse groups to identify a common research problem and progressively develop a collaborative project. The courses addressed topics including data quality and profiling, data integration, vector databases, fairness and responsible data management, Semantic Web and knowledge graphs, concept drift, ethical and equitable data science, and scientific communication. Rather than treating these sessions as interventions whose learning effect could be measured, we consider them as conceptual and methodological inputs that teams could mobilize while developing their sprint projects.\\
The sprint progressed from identifying common ground and brainstorming a joint research opportunity to proposal development, mentor feedback, and a final pitch. The impact of the DCS is therefore assessed qualitatively rather than through quantitative learning measures or content-retention tests. Evidence comes from the ways participants interacted within their groups and with DCS organizers and mentors, integrated perspectives and methods introduced during the school, refined ideas emerging from these interactions, and transformed them into collaborative research projects. The subsequent consolidation of these projects and their reporting as contributions in this paper constitute observable outcomes of this co-construction process, without implying a causal effect of individual courses on participants' learning or longer-term research trajectories.}

In addition to the internal DCS activities, participants were fully integrated into the main ADBIS 2025 conference. They were encouraged to present their work through posters and engage in informal discussions with other attendees during breaks and social activities. The poster sessions, in particular, provided an opportunity for students to communicate both their individual research and the emerging group visions, and to receive feedback from a wider audience of researchers and practitioners.

\subsection{Documented Outputs and Assessment}
The primary outcome of the DCS was the development of four group-level research visions, three of which are presented in this paper. Each vision reflects a synthesis of the participants’ individual research interests, shaped through discussion, negotiation, and collective reasoning. Despite addressing different domains and problems, all groups converged on a common presentation structure, emphasizing a clear problem statement, a critical analysis of limitations in the current state of the art, and a forward-looking framework outlining potential solutions, advantages, and open challenges.

Beyond these tangible research artifacts, the DCS produced several intangible yet significant outcomes. Participants reportedly appreciated the value of the Doctoral Consortium School as a highly effective environment for networking and mentoring, and as a meaningful contribution to the advancement of their research activities. The DCS was also widely perceived as a powerful source of inspiration, stimulating new research directions and encouraging participants to broaden and rethink their scientific perspectives. The sustained interaction with mentors and peers fostered a sense of belonging to the research community and highlighted the importance of collaboration in tackling complex, real-world problems.

Overall, the ADBIS 2025 Doctoral Consortium School demonstrated how a collaborative, mentor-supported, and vision-oriented format can complement traditional doctoral consortium models. By emphasizing collective creativity and interdisciplinary exchange, the DCS provided participants with both concrete research directions and professional connections, contributing to the maturation of their future research careers.

\revone{The four group visions constitute the principal documented outputs of the DCS. For the groups that agreed to further develop their sprint projects and contribute them to the present paper, the collaborative process continued beyond the school itself. Regular interaction with the DCS coordinators was maintained through Slack, where dedicated channels were created for each group to support the refinement of project ideas, follow progress, and discuss emerging methodological and technical issues. A separate general channel was used to coordinate the preparation of the joint paper, align contributions across groups, and organize successive rounds of writing and revision. This post-DCS interaction provides additional process evidence of sustained engagement in the co-construction of the projects, although it is not treated as a quantitative measure of impact. }

\revtwo{
The 2025 edition did not include a pre-specified questionnaire or a pre-/post-assessment designed to measure the impact of the \emph{Research Innovation Sprint}. A separate survey was administered during the DCS to collect participants’ impressions and evaluations of the courses. These survey responses provide evidence about participants’ perceptions of the relevance and quality of the instructional component, but they were not designed to assess changes attributable to the sprint or to measure its effects on collaborative research development. Feedback concerning the sprint itself emerged mainly through interactions among participants, mentors, and organizers and was not collected or analyzed systematically. We therefore do not use these informal comments as empirical evidence of impact. Instead, we distinguish the course-survey results from the qualitative evidence associated with the sprint, namely the observable collaborative process and the research outputs subsequently developed and consolidated by the groups.}

\revone{The organizers can conclude that the DCS format was feasible within the available time and that all four groups were able to develop and articulate shared research visions through the collaborative sprint. Claims regarding broader effects, such as sustained learning, increased research self-efficacy, stronger sense of belonging, or longer-term collaboration, remain provisional and require systematic evaluation. Future editions should therefore adopt a mixed-method assessment combining pre-/post-DCS questionnaires on collaboration and research self-efficacy, structured observation of group interactions, immediate qualitative feedback on both the courses and the sprint, and longitudinal follow-up to examine whether the experience leads to sustained collaborations, joint research activities, or publications.}

\section{Bias-Aware and RAG-Based Error Detection System in Clinical Data}\label{sec:biasrag}



LLMs are rapidly being explored as decision-support tools in healthcare, from triage chatbots to summarization of clinical notes and support for diagnostic reasoning \citep{ruga2024role,huang2024assessment}. At the same time, a growing body of work has demonstrated that even state-of-the-art models can reproduce or amplify racial, gender, and socio-economic biases in high-stakes clinical tasks, including differential treatment recommendations and performance gaps across demographic groups \citep{Zack2024,Mahajan2025}. Recent frameworks for bias evaluation in clinical LLMs have begun to systematize how such harms are measured, emphasizing domain-specific test suites, careful construction of counterfactual patient scenarios and stratified reporting of performance across sensitive attributes \citep{Templin2025}. In parallel, retrieval-augmented generation (RAG) has been proposed as a way to ground model responses in external knowledge, with systematic reviews highlighting its promise for improving factuality and coverage in healthcare applications by retrieving guidelines, scientific literature and structured knowledge bases before generation \citep{Amugongo2025}. However, most current deployments and evaluations still treat clinical correctness and social fairness as largely separate objectives. Work on RAG-enhanced clinical prediction over electronic health records (EHRs), for example, shows performance gains from incorporating external medical knowledge but does not explicitly address bias in error patterns across patient subgroups \citep{Xu2024}. More broadly, fairness benchmarks in other regulated domains (e.g., law and finance) demonstrate that domain-specific testbeds and protocols are necessary to expose and mitigate subtle biases in text processing pipelines, but have not yet been transferred to clinical data quality and error detection scenarios \citep{Chalkidis2022,Vats2025}. 

\begin{exmp}
Consider an LLM-based system used to automatically inspect electronic health records for data quality issues prior to downstream clinical use. For a patient admitted with shortness of breath, the system flags an apparent inconsistency between a documented diagnosis of chronic kidney disease and an order for a contrast-enhanced imaging exam. To justify the alert, the model retrieves relevant clinical guidelines and institutional policies, generating a natural language explanation that attributes the inconsistency to a likely documentation error.
When deployed at scale across multiple hospitals, however, systematic differences begin to emerge. Similar inconsistencies may be flagged more frequently in records from certain institutions, largely due to local documentation conventions. In addition, the explanations generated by the system may differ across patient subgroups, as could be the case for older patients or patients from lower socio-economic backgrounds.
As a result, biased error detection and explanation may be propagated into downstream clinical analyses and decision-making pipelines, reinforcing existing inequities while appearing clinically justified on a case-by-case basis.
\end{exmp}

This creates an urgent need for approaches that jointly consider clinical validity, data quality and fairness when LLMs are used to inspect and correct clinical data. 
In this section, a core problem is investigated: how to design an LLM- and RAG-based pipeline that can (i) detect and explain errors in clinical data at the level of individual records, while (ii) being explicitly aware of and constrained by fairness considerations across sensitive patient attributes and institutional contexts. 

\subsection{Current Limitations}
A review of the state of the art reveals a gap in both LLM-related work and RAG-based approaches considering the stated problem.
Recent evaluations of clinical LLMs have highlighted that models can exhibit cognitive biases mirroring those of human clinicians, including anchoring and confirmation bias, leading to systematically different error profiles across patient groups and clinical scenarios \citep{Mahajan2025}. Bias-evaluation frameworks in healthcare LLMs provide metrics and testbeds, but typically treat bias as a property of end-task predictions (e.g., diagnostic suggestions) rather than of the intermediate data quality assessments that shape what is recorded and later modeled \citep{Templin2025,Zack2024}. 

Considering existing evaluation frameworks for RAG, these focus primarily on dimensions such as factuality, robustness, and efficiency \citep{Zhou2024}, with fairness often treated as an emerging but secondary dimension that is not yet applied in concrete system designs. At the same time, recent work has shown that RAG itself can introduce or amplify unfairness by selectively retrieving evidence that is demographically skewed or contextually biased, leading to disparate error rates in downstream generation \citep{Wu2025,Avula2025,Zhao2025}. In addition, existing approaches to clinical data validation largely rely on static rule sets, schema constraints, and manually engineered consistency checks, which are costly to maintain and often brittle when confronted with new coding practices, clinical pathways, or institution-specific documentation styles \citep{karystianis2019rule, wang2020rule}. In healthcare, RAG pipelines have largely been optimized for predictive performance or factual alignment with clinical knowledge sources \citep{Xu2024,Amugongo2025}, but error analysis remains mostly aggregate and model-centric rather than record-centric and bias-aware. Outside the clinical domain, agentic frameworks for bias-aware retrieval and structured-data audits illustrate that LLM-based agents can be orchestrated to identify and highlight biased patterns in content or tabular data \citep{Singh2025,Li2025}. However, these approaches are not tailored to clinical data models (e.g., EHR schemas, coding systems, and outcome variables), nor do they couple bias detection with domain-specific error taxonomies such as mis-coding, implausible values, or inconsistent temporal sequences. 
In parallel, fairness work on RAG has identified specific mechanisms through which bias can be introduced, such as skewed retrieval scores for documents associated with certain demographic or topical subpopulations, and propagation of these skews into generated outputs \citep{Wu2025,Avula2025,Zhao2025}. Yet these studies are generally conducted on synthetic or open-domain QA benchmarks, with limited attention to the particular structure of clinical datasets, where errors may be entangled with historical inequities in diagnosis, treatment, and documentation. Trustworthiness surveys for RAG provide high-level taxonomies of fairness, transparency, and accountability dimensions \citep{Zhou2024}, but do not spell out concrete architectural patterns for bias-aware error detection in medical records. Outside healthcare, bias auditing frameworks for legal text, finance and structured data demonstrate the feasibility of domain-specific fairness benchmarks and LLM-based audit agents \citep{Chalkidis2022,Vats2025,Li2025,Singh2025}, yet they do not directly address the joint problem of (1) detecting clinically meaningful data errors and (2) attributing those errors, and the system's corrections, across sensitive attributes. As a result, there is currently no end-to-end framework that integrates clinical error taxonomies, RAG-based grounding, and explicit fairness monitoring at the level of individual record assessments.
In Table \ref{tab:current_limitations}, a brief overview of the analyzed works is presented. The columns compare the desired features of a complete and fair system, such as the one we aim to propose, with those currently present or partially addressed in the literature. 

\begin{table}[!ht]
\centering
\small
\begin{tabular}{lccccc}
\hline
 & \textbf{Bias} & \textbf{Record-} & \textbf{RAG} & \textbf{Domain-specific} & \textbf{Structured} \\
 & \textbf{aware} & \textbf{centric analysis} & \textbf{grounded} & \textbf{for clinical data} & \textbf{explanations} \\
\hline
Mahajan et al.~\cite{Mahajan2025} & $\sim$ & - & - & - & - \\
Templin et al.~\cite{Templin2025} & \checkmark & - & - & - & - \\
Zack et al.~\cite{Zack2024} & \checkmark & - & - & - & - \\
Zhou et al.~\cite{Zhou2024} & - & - & \checkmark & - & - \\
Wu et al.~\cite{Wu2025} & $\sim$ & - & \checkmark & - & - \\
Avula et al.~\cite{Avula2025} & $\sim$ & - & \checkmark & - & - \\
Zhao et al.~\cite{Zhao2025} & $\sim$ & - & \checkmark & - & - \\
Karystianis et al.~\cite{karystianis2019rule} & - & - & - & \checkmark & - \\
Wang et al.~\cite{wang2020rule} & - & - & - & \checkmark & - \\
Xu et al.~\cite{Xu2024} & - & - & \checkmark & - & - \\
Amugongo et al.~\cite{Amugongo2025} & - & - & \checkmark & - & - \\
Singh and Ngu~\cite{Singh2025} & \checkmark & - & - & - & $\sim$ \\
Li et al.~\cite{Li2025} & \checkmark & - & - & - & $\sim$ \\
Chalkidis et al.~\cite{Chalkidis2022} & \checkmark & - & - & - & $\sim$ \\
Vats et al.~\cite{Vats2025} & \checkmark & - & - & - & $\sim$ \\
\textbf{Our vision} & \checkmark & \checkmark & \checkmark & \checkmark & \checkmark \\
\hline
\end{tabular}%
\caption{Summary of current limitations in related clinical LLM and RAG approaches. Cells indicate if the feature is fully supported (\checkmark), partially supported ($\sim$), or not supported (-).}
\label{tab:current_limitations}
\end{table}

The Table clearly shows that, in many cases, solutions have been proposed to address a specific problem, but they often fail to account for other critical aspects. As a result, these systems tend to focus narrowly on a single domain issue. In real-world contexts, rather than treating each domain in isolation, it is essential to design a truly comprehensive system that integrates multiple considerations, while remaining mindful of both implementation and maintenance costs.

Given this scenario, we therefore define our problem as designing a \emph{bias-aware clinical error detection agent} that operates on heterogeneous clinical data, uses RAG to ground its reasoning in trustworthy medical knowledge, and produces both error flags and structured explanations that can be audited for fairness across patient and site-level subgroups.
While these methods can capture obvious anomalies (e.g., impossible lab values or missing mandatory fields), they struggle with nuanced, context-dependent errors such as misaligned diagnoses and procedures, implausible temporal orderings or inconsistent narratives across notes and structured fields.
\subsection{Vision and Challenges}
Our vision is a bias-aware error detection framework in which clinical data are continuously inspected by an LLM-based agent that is grounded in authoritative medical knowledge through RAG, and where every error flag and proposed correction is accompanied by structured explanations and fairness-aware diagnostics. Conceptually, the system would integrate three strands of prior work: (i) clinical bias-evaluation frameworks and testbeds that define how to probe LLMs in healthcare settings \citep{Templin2025,Mahajan2025,Zack2024}, (ii) RAG architectures for clinical prediction and knowledge-intensive reasoning over EHRs and domain corpora \citep{Xu2024,Amugongo2025}, and (iii) fairness-aware RAG and agentic pipelines that measure or mitigate disparities in retrieval and generation \citep{Wu2025,Avula2025,Zhao2025,Zhou2024,Singh2025,Li2025}. Inspired by legal and financial benchmarks that explicitly encode fairness constraints into evaluation \citep{Chalkidis2022,Vats2025,Wiratunga2024}, we aim to define clinical error-detection tasks that are stratified by patient demographics, institutions, and clinical contexts, allowing the system to surface not only where errors occur but also for whom and under what conditions they are most frequent.

\begin{figure}[t]
    \centering
    \includegraphics[width=0.85\linewidth]{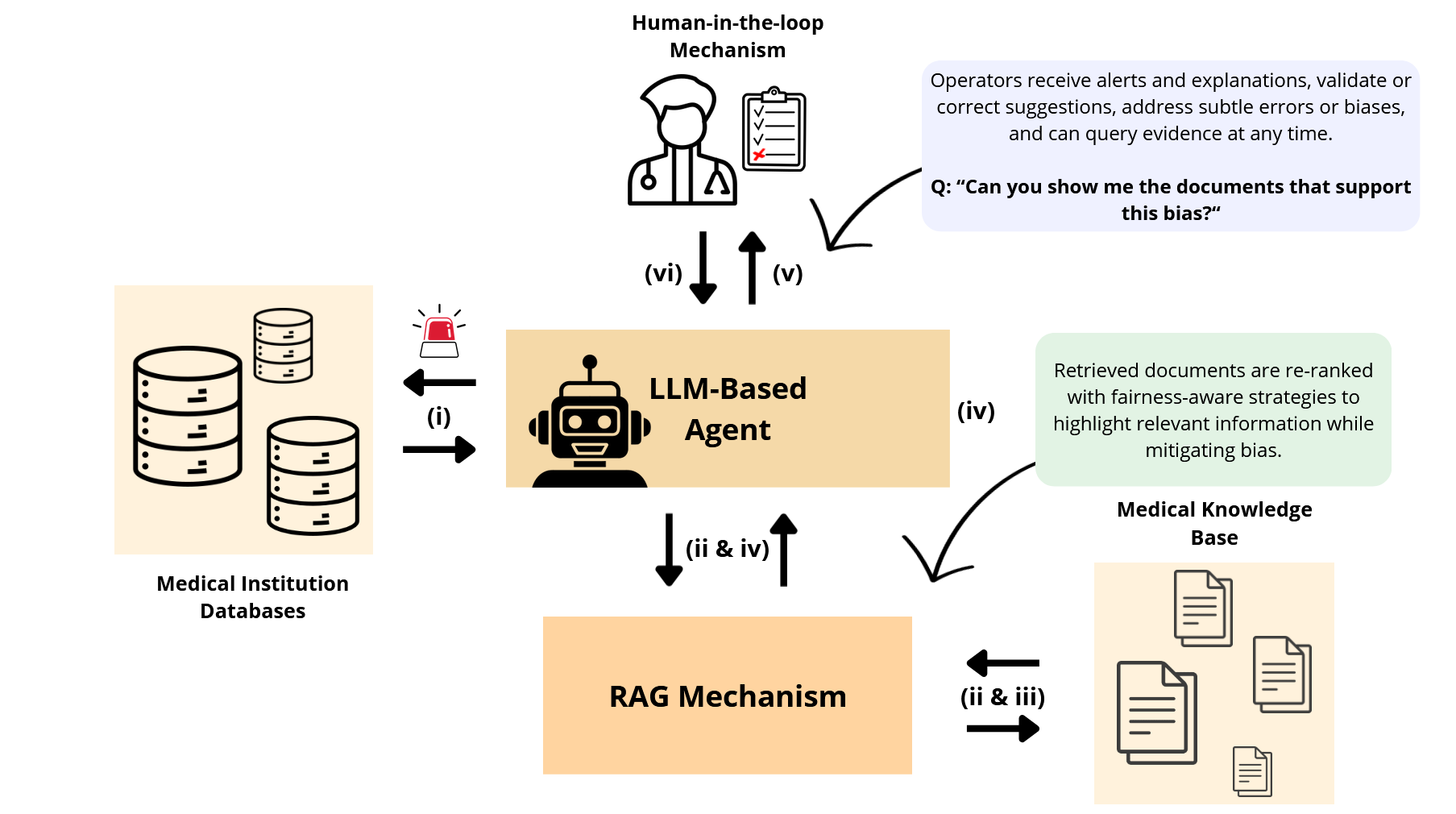}
    \caption{Framework pipeline based on an LLM agent that detects errors and biases in clinical data and presents them to clinicians for review or correction.}
    \label{fig:g2_pipeline}
\end{figure}

The framework we propose is sketched in \Cref{fig:g2_pipeline}: it operates primarily in a proactive, push-based auditing mode, continuously flagging potential clinical data errors and associated fairness issues, while also supporting interactive, query-driven exploration by clinicians for validation, explanation, and governance. The whole system is structured around an LLM-based agent that manages the entire process of error detection and explanation.

\begin{itemize}
    \item The agent (i) continuously scans EHRs to identify potential anomalies, such as conflicting diagnostic codes, implausible laboratory values, or temporal inconsistencies. 
    \item When a potential issue is detected, the agent retrieves relevant evidence from clinical guidelines, institutional protocols, and scientific literature through a RAG module (ii).
    \item These retrieved documents are then re-ranked (iii) using fairness-aware strategies, ensuring that the most relevant information is highlighted while avoiding systematic bias toward specific patient groups or institutional contexts.
    \item Based on re-ranked evidence, the LLM generates structured, interpretable explanations for each flagged error (iv), translating data and documents into operator-readable language. The agent coordinates the overall process while the LLM focuses solely on reasoning and communication, without autonomously deciding what to investigate.
    
    
    \item Human oversight remains central to the framework. Alerts and explanations are presented to operators (v), who validate or correct suggestions, intervene on subtle or biased errors, and can query the system at any point to explore evidence (vi). 
    
\end{itemize} 

This human-in-the-loop feedback continuously refines the fairness-aware re-ranking, creating a learning loop in which the system grows progressively more reliable, transparent, and equitable.
Obviously, since this is only a conceptual implementation at this stage, the benefits of using a single LLM that both supports the agent and serves as a communication interface with the medical operator, versus having two separate modules, are not yet known, showing that real-world experimentation is necessary.
However, realizing this vision raises several technical and methodological challenges. 
\begin{enumerate}
    \item First, designing retrieval pipelines that both maximize clinical relevance and control for bias requires rethinking document selection and ranking, potentially leveraging re-ranking strategies that explicitly optimize for fairness-aware objectives in addition to relevance \citep{Zhao2025}.
    \item Second, quantifying bias at the level of error detection and correction demands new metrics that extend beyond conventional predictive fairness definitions, capturing disparities in which records are flagged, how errors are described, and which corrections are recommended \citep{Avula2025,Wu2025,Zhou2024}. 
    \item Third, integrating bias-aware agents and structured-data bias inspectors into clinical workflows requires careful consideration of privacy, governance and human-in-the-loop oversight, building on recent work that uses multi-agent LLM frameworks to orchestrate bias audits over heterogeneous datasets \citep{Singh2025,Li2025}.
    \item Finally, there is a need for open, domain-specific benchmarks, analogous to FairLex and CBR-RAG-style case collections in law but tailored to clinical data models and error taxonomies, that enable reproducible comparison of bias-aware error detection systems \citep{Chalkidis2022,Wiratunga2024}.
\end{enumerate}

Summarizing the observations from the proposed vision and reflecting on the desired features highlighted in Table \ref{tab:current_limitations}, a system of this type should include the following key features:

\begin{itemize}
    \item \textbf{Bias-aware retrieval pipelines:} Selecting and ranking clinical documents to maximize relevance while controlling for bias, potentially using re-ranking strategies that optimize for fairness alongside clinical relevance \citep{Zhao2025}.
    
    \item \textbf{Quantifying bias in error detection:} Developing metrics that capture disparities not only in which records are flagged but also in how errors are described and which corrections are recommended \citep{Avula2025,Wu2025,Zhou2024}.
    
    \item \textbf{Integrating agents into workflows:} Coordinating LLM-based agents and structured-data bias inspectors with privacy, governance, and human-in-the-loop oversight \citep{Singh2025,Li2025}.
    
    \item \textbf{Domain-specific benchmarks:} Creating open, clinical data benchmarks with error taxonomies, patient demographics, and institutional contexts to enable reproducible evaluation \citep{Chalkidis2022,Wiratunga2024}.
    
    \item \textbf{Structured explanations:} Providing transparent, auditable explanations for each error flag and proposed correction, enabling fairness-aware assessments across patient subgroups.
\end{itemize}

Addressing these challenges will, we argue, enable a new class of clinical data quality tools that are not only more powerful and adaptable than static rule engines, but also more transparent and accountable in how they distribute errors and corrections across patient populations.

\section{Policy-based orchestration of Federated Learning pipelines} \label{sec:fl}

Federated Learning (FL) is a popular technique that allows multiple parties to create a joint global model while keeping each party's data local~\cite{Yang2019}. A typical application scenario is the management and sharing of health data (e.g., clinical information from patients with neurodegenerative diseases), which is essential for advancing biomedical research and improving diagnostic and therapeutic strategies. Indeed, hospitals are increasingly relying on machine learning (ML) methods for these tasks, which require large and diverse data sets to achieve high model performance. By sharing their data with each other, hospitals can further improve the utility of the model and gain more accurate and robust decision-support tools. 

The collection and sharing of sensitive data raise significant privacy concerns, including risks of re-identification that may lead to discrimination~\cite{zhangMembership2022,sarkarDeidentification2024}.
Unfortunately, FL approaches alone are not sufficient to protect such data. Adversaries, gaining access to the joint model, can run attacks, such as membership inference attacks (MIA), which potentially allow them to re-identify subjects and patients~\cite{Shokri2017}. 


To fend off such attacks, privacy protection mechanisms can be applied on the raw data sets or during model training~\cite{Abadi2016}. Such methods often modify the data or the model parameters in order to safeguard privacy. 
For example, Differential Privacy (DP) is a formal privacy notion, which is popularly used in such applications~\cite{Dwork2006b}.
However, with increasing privacy protection, the utility of the model decreases. 
Additionally, the involved FL parties might have different requirements with regard to privacy and utility of the resulting model or are restricted as to what data quality and model utility they can offer. Fixed FL settings are often not sufficient in such cases to satisfy all parties' requirements. In addition, the requirements might contradict each other and make it impossible to satisfy them at the same time. 
Therefore, a negotiation process is required that identifies such contradictions and derives a compromise solution with relaxed settings that remain acceptable to all parties. 


\begin{exmp}:
Consider a system architecture with the following parties. 
(i) A set of users that hold sensitive (health) data and each builds a local ML model from their own data. A user can be, for example, a hospital with sensitive clinical data about its patients. 
(ii) A central FL server, which receives the model parameters of each user and is tasked with the aggregation of those models into a joint model. Furthermore, on each model update that the server receives from a user, it recalculates the joint model and sends the parameters of the resulting joint model back to the users. 

The users have different requirements with regard to the utility of the joint model. For example, they might require an Area Under the Curve (AUC) of at least 80\% and can offer themselves good data quality. They also have different legal requirements with regard to their own data and might thus apply different privacy mechanisms or parameters on their local models before sending them to the central FL server. For example, they might apply DP with a strict privacy budget of $\epsilon=0.1$, which leads to a decreased utility of their local model. Finally, the users and the central FL server can have different requirements regarding the computational complexity of the joint model. The FL server might, for example, restrict the available computational resources so that the joint model will be trained in a limited number of epochs. 

These privacy, utility, and efficiency requirements of the different users might be contradictory. For example, models trained with very high privacy requirements might not be able to exceed a certain maximum AUC. Similarly, the efficiency constraint might limit the utility of the resulting model. 
\end{exmp}

In this scenario, an automated negotiation process is required, which takes into account each user's requirements, detects conflicts, and continuously proposes relaxations until an agreement is reached between all users.

\subsection{Limitations of Existing Approaches}

The practical deployment of  FL in high-stakes domains like healthcare is currently limited by a fundamental tension between theoretical privacy guarantees and operational utility. A systematic review by \cite{healthcare13212760} underscores that while FL is transformative for public health, enabling tasks such as outbreak detection without raw data exchange, its implementation remains in a nascent stage. Adhering to ``Preferred Reporting Items for Systematic Reviews and Meta-Analyses" (PRISMA) 2020 guidelines \cite{Prisma} to analyze studies through mid-2025, the authors advocate for standardized FL pipelines and reference architectures, specifically calling for unified protocols for EHRs and fairness-aware metrics to ensure model robustness across diverse populations. However, a significant barrier to this standardization is the dependence on static, single-mechanism defense strategies. As noted by  \cite{baiMembership2024}, such approaches fail to account for the heterogeneity of threat models, such as \textit{Membership Inference Attacks} (MIA), and the diverse requirements of federated clients. This challenge is formally quantified by \cite{Zhang2023}, which establishes a \textit{No-Free-Lunch (NFL) Theorem} for FL and demonstrates that it is mathematically unrealistic for any FL method to simultaneously optimize privacy, utility, and efficiency. While frameworks like \textit{FLUP} \cite{Zhou2022} attempt to mitigate this rigidity through personalized user-level differential privacy (PDP) using game-theoretic models, they primarily focus on mathematical optimization rather than the broader administrative context. 

While individual components of the \textit{privacy-utility-efficiency} trilemma have been addressed, such as through PDP~\cite{Zhou2022} or unified trade-off frameworks~\cite{Zhang2023}, a significant gap remains in the \emph{orchestration} of these components within heterogeneous, multi-institutional environments~\cite{baiMembership2024}. 
A comprehensive scoping review identified key governance mechanisms, categorized into procedural, relational, and structural themes, to manage the ethical and privacy concerns inherent in healthcare FL~\cite{eden2025scoping}. Procedural mechanisms, such as contractual agreements and ongoing monitoring, define the parameters for appropriate data use, while structural roles like the ``data steward" are essential for ensuring local data preprocessing and standard compliance at each node.

The necessity of orchestration has led to the design of data architectures that integrate these contractual agreements, policies, and clear roles directly into the design. For instance, \textit{Data Mesh} architectures are proposed to strike a balance between node autonomy and global robust governance \cite{li2024empowering, bisquert2024healthmesh}. Similarly, other FL approaches adopt \textit{data space architectures} which enforce compliance and data sovereignty through the implementation of machine-readable policies and data connectors \cite{mitrovskaFederatedLearningGovernance2024}. However, while these systems successfully systemize governance, they do not provide the means to automate policy conflict detection or the mediation required to resolve these conflicts in multi-stakeholder scenarios where individual institutional requirements may be mutually exclusive.

As depicted in Table \ref{tab:governance_limitations}, the primary limitation of the current state-of-the-art is the absence of a governance layer that automates and mediates the possible conflicts between legal and institutional policies and the low-level configuration of the FL pipeline. This lack of automated reconciliation leaves a critical gap in the \textit{privacy-utility-efficiency} trilemma. Without dynamic conflict resolution, systems often struggle to reach a viable consensus for cross-institution collaboration.

\begin{table}[!t]
\centering
\small
\begin{tabular}{lcccc}
\hline
 & \textbf{Trilemma} & \textbf{Structural} & \textbf{Data} & \textbf{Automated} \\
 & \textbf{Optimization} & \textbf{Governance} & \textbf{Policies} & \textbf{Mediation} \\
\hline
FLUP~\cite{Zhou2022} & \checkmark & - & - & - \\ 
NFL Framework~\cite{Zhang2023} & \checkmark & - & - & - \\ 
Data Mesh~\cite{li2024empowering} & $\sim$ & \checkmark & - & - \\ 
Data Spaces~\cite{mitrovskaFederatedLearningGovernance2024} & $\sim$ & \checkmark & \checkmark & - \\ \textbf{Our vision} & \checkmark & \checkmark & \checkmark & \checkmark \\ 
\hline
\end{tabular}%
\caption{Comparison with related FL works. Cells indicate if the feature is fully supported (\checkmark), partially supported ($\sim$), or not supported (-).}
\label{tab:governance_limitations}
\end{table}

\subsection{Vision and Challenges}
Our primary vision is a \textit{policy-based governance layer} as an automated middleware grounded on \textit{hybrid reasoning}, combining LLMs with Symbolic Logic. The system automates translation, negotiation, and monitoring of FL parameters (such as privacy budgets, clipping norms, and communication rounds) to satisfy heterogeneous \textit{Offers} (e.g., data privacy or quality constraints) and \textit{Demands} (e.g., utility goals or infrastructure obligations) of all collaborating institutions. This layer functions as an intelligent mediator between the Central FL Server, which may be managed by a research group, and Local Hospital Nodes, orchestrating and finding the optimal parameters for the \textit{privacy-utility-efficiency trilemma} \cite{baiMembership2024}. As depicted in Figure \ref{fig:group3governancelayer}, our proposed workflow encompasses the following steps:

\begin{figure*}
    \centering
    \includegraphics[width=.9\textwidth]{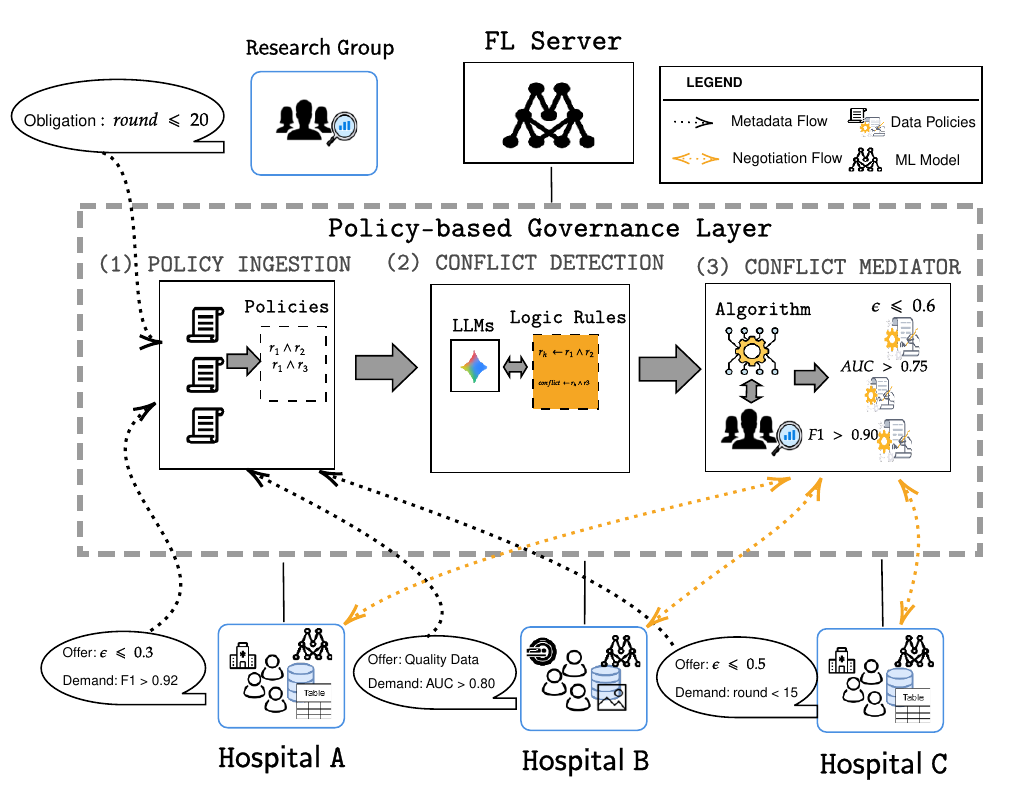}
    \caption{Policy Governance Layer Overview}
    \label{fig:group3governancelayer}
\end{figure*}

\begin{enumerate}
    \item \textbf{Policy Ingestion:} The layer ingests heterogeneous policy inputs, ranging from global policies (e.g., ``Convergence of model must be max 20 rounds") to local policies (e.g., ``F1 model \footnote{“F1 score, the harmonic mean of precision and recall, should be at least 0.92”.} score should be at least 0.92" or ``maximum privacy budget $\epsilon$ is 0.3"). These policies are ingested in a standardized machine-readable format (e.g., Open Digital Rights Language (ODRL)\footnote{https://www.w3.org/TR/odrl-model/}).
    \item  \textbf{Hybrid Conflict Detection:} The hybrid engine identifies conflicts between policies by combining \textit{Symbolic Reasoning} (i.e., logical rules) for hard constraints (e.g., mathematical impossibilities) with \textit{LLM Reasoning} for implicit constraints (e.g., finding conflicts between infrastructure limits and higher privacy).
    \item \textbf{Conflict Mediation \& Negotiation} In this phase, an algorithm tries to find the optimal parameters. If a direct solution is impossible, this module triggers a negotiation loop, proposing specific parameter relaxations through policies to the relevant parties (e.g., ``Relax $\epsilon$ by 0.1 to meet AUC target''). Once training begins, it monitors live metrics through policy enforcement mechanisms~\cite{hmimou2025}.  Unlike static FL systems~\cite{eden2025scoping}, it allows for dynamic compromise during setup and halts execution immediately if a node deviates from the agreed policies.
\end{enumerate}

Unlike existing FL systems that enforce static, predefined FL parameters, our system actively and dynamically proposes optimal FL parameters (e.g., differential privacy budgets or communication rounds) to resolve conflicts and maximize data utility while strictly adhering to all infrastructural and legal constraints. However, realizing such an architecture requires addressing three critical challenges. 

\begin{enumerate}
    \item First, while our LLM-symbolic approach ensures traceability and transparency within the reasoning chain, the inherent heterogeneity of policies means that translating potentially ambiguous policies into strict FL parameters remains susceptible to LLM hallucinations.
    \item Second, to prevent negotiation deadlocks arising from mutually exclusive constraints (e.g., rigid privacy vs. high utility), the negotiation loop includes decay mechanisms that progressively relax soft constraints or rely on a human in the loop intervention. 
    \item Finally, to minimize computational overhead, heavy reasoning is confined to the setup phase, while runtime monitoring relies on lightweight rule-based checks.
\end{enumerate}





\section{TEMPUS: A Framework for LLM-assisted Temporal Knowledge Graph Construction} \label{sec:tempus}
Time is a fundamental aspect of knowledge. Knowledge is therefore not static but dynamic, and must be understood as an evolving structure whose theories, concepts, and relationships change over time.
Knowledge Graphs (KGs) are commonly represented as graph-structured data using RDF triples of the form \textit{\( < \)Subject, Predicate, Object\( > \)}. A well-known limitation of standard Resource Description Framework (RDF) based KGs is the problem of reification, i.e., the difficulty of representing statements about statements in an expressive manner. This limitation makes it challenging to associate additional metadata, such as temporal information, with individual statements. Recent extensions of RDF, such as RDF$\star$\footnote{\url{https://w3c.github.io/rdf-star/cg-spec/editors_draft.html}}, provide more concise syntactic support for annotating statements with metadata, while preserving RDF’s underlying triple-based data model. However, in RDF$\star$ the temporal component is still treated as metadata attached to a statement rather than as a core dimension of the fact, and the approach does not provide a uniform abstraction suitable for reasoning or learning. 

\textit{Temporal Knowledge Graphs (TKGs)} address this need by modeling facts as quadruples of the form \textit{\( < \)Subject, Predicate, Object, Timestamp\( > \)}~\cite{cai2024surveytemporalknowledgegraph, Zhu.2025}, treating time as a first-class component of each fact. In this setting, the timestamp typically serves as an annotation indicating the temporal validity of a fact and does not require a fully specified temporal semantics. Unlike temporal databases, TKGs
do not maintain multiple competing versions of the same fact, but instead model the temporal evolution of knowledge through time-stamped relations.

The real-world information typically used to construct a TKG usually appears in text or other unstructured formats, and the temporal aspects are not always clearly expressed. LLMs can help extract relevant information, but are prone to hallucination, producing incomplete or inaccurate outputs \cite{HuangLLMhallucinations}. Because of this, a Human-in-the-Loop (HITL) approach for additional verification and human review is important when representing evolving concepts in a TKG.

Moreover, real-world data often exists in heterogeneous formats and spans varying temporal granularities, which poses additional challenges for temporal knowledge representation. To efficiently store such temporal information inside a TKG and make it accessible to downstream applications, an end-to-end processing pipeline is required.
Such a pipeline involves: (i) defining a unified schema for the heterogeneous data, (ii) extracting and cleaning structured knowledge, (iii) assigning temporal properties, and (iv) integrating human validation. Together, these steps support the construction of reliable TKGs capable of representing evolving knowledge in a consistent manner. 


To address the presented challenges, we propose \textbf{TEMPUS}: \textbf{TE}mporal \textbf{M}ulti-source \textbf{P}rocessing for \textbf{U}nified \textbf{S}emantics, a flexible, modular framework for constructing and updating Temporal Knowledge Graphs. 
\textbf{TEMPUS} is using LLMs for knowledge extraction, a subsequent data cleaning pipeline, and incorporates HITL validation, allowing it to handle heterogeneous data sources, evolving knowledge, and domain-specific customization.
\subsection{Current Limitations}
While prior work has made important progress in TKG construction, several limitations remain that motivate the need for a unified framework such as TEMPUS.
Table~\ref{tab:TKG_limitations} summarizes related work relevant to the proposed TEMPUS framework, with a focus on TKG construction, HITL approaches, data cleaning methods and temporal features. The following presented related works all present TKGs.

\begin{table}[!ht]
\centering
\small
\begin{tabular}{lccccc}
\hline
 & \textbf{General-} & \textbf{Data} & \textbf{Includes} & \textbf{Modular} \\
 & \textbf{purpose} & \textbf{cleaning} & \textbf{HITL} & \textbf{Framework}\\
\hline
Person-Job TKG~\cite{Zhang.2025.PersonTKG} & - & - & - & - \\ 
DocTRE~\cite{Zhu.2025} & - & $\sim$ & \checkmark & \checkmark \\ 
MedKGent~\cite{Zhang.2025.MedKGent} & - & - & - & - \\ 
Electronic Health Records TKG~\cite{Carvalho.2024} & - & \checkmark & - & -  \\ 
RAG Meets TKG~\cite{han2025ragmeetstemporalgraphs} & \checkmark & - & - & - \\  
\textbf{Our vision (TEMPUS)} & \checkmark & \checkmark & \checkmark & \checkmark \\  
\hline
\end{tabular}%
\caption{Comparison with related TKG works. Cells indicate if the feature is fully supported (\checkmark), partially supported ($\sim$), or not supported (-).}
\label{tab:TKG_limitations}
\end{table}

 
%
%
While existing approaches, to the best of our knowledge, fall short of supporting general-purpose scenarios \cite{Zhu.2025, Zhang.2025.PersonTKG, Zhang.2025.MedKGent, Carvalho.2024}, they largely overlook the role of HITL \cite{ han2025ragmeetstemporalgraphs, Zhang.2025.PersonTKG, Zhang.2025.MedKGent, Carvalho.2024}. In particular, the integration of structured human feedback for validation, correction, and iterative refinement is either absent or only marginally addressed. 
\\
Moreover, support for robust data cleaning and modular design remains limited. In some cases, the reported data appear to be generated ad hoc \cite{Zhu.2025} and therefore cannot be considered suitable for rigorous evaluation; such cases are marked with a $\sim$.

However, existing approaches suffer from some limitations, which can be summarised as follows:
\begin{enumerate}
    \item \textbf{Limited focus on data extraction and cleaning.} Many TKG methods rely on datasets where temporal facts are already structured, and therefore do not address the earlier steps of extracting and standardising such information from raw sources.

    \item \textbf{LLM-generated outputs require verification.} When LLMs are used for information extraction, their outputs may include inaccuracies or unsupported details, and current TKG approaches typically just rely on human post-hoc validation (or not include human validation steps at all). Nevertheless, multiple works \cite{Alshami2023, Bacinger2022} have shown that the inclusion of human validation contributes to improved accuracy.

    \item \textbf{No widely adopted end-to-end construction workflow.} Work on schema design, data extraction, and temporal reasoning often appears separately, and there is not yet a commonly used process that brings these elements together for building temporal knowledge graphs. In addition, the modular nature of the multi-stage process allows individual stages to be executed independently, making it possible to start from intermediate points in the pipeline.


    \item \textbf{Finding datasets that adequately support general-purpose objectives remains challenging}, which makes training a general-purpose LLMs difficult. As a result, there have been relatively few attempts to develop general-purpose LLM-based TKG generators such as TEMPUS. However, recent advances in small language models (SLMs) \cite{smalllanguagemodelsfuture} are making this previously impractical goal increasingly achievable, as relevant data have become easier to obtain.
\end{enumerate}

\subsection{Vision and Challenges}

To achieve a straightforward and transparent way of gathering data and building a queryable TKG, we propose a human-validated, LLM-assisted workflow that supports the full lifecycle of data acquisition, schema construction, and temporal integration. The core vision is to combine the scalability of LLMs with systematic HITL validation, ensuring that each intermediate artifact remains inspectable, correctable, and explainable.





\begin{figure}[!t]
    \centering
    \includegraphics[width=0.75\linewidth]{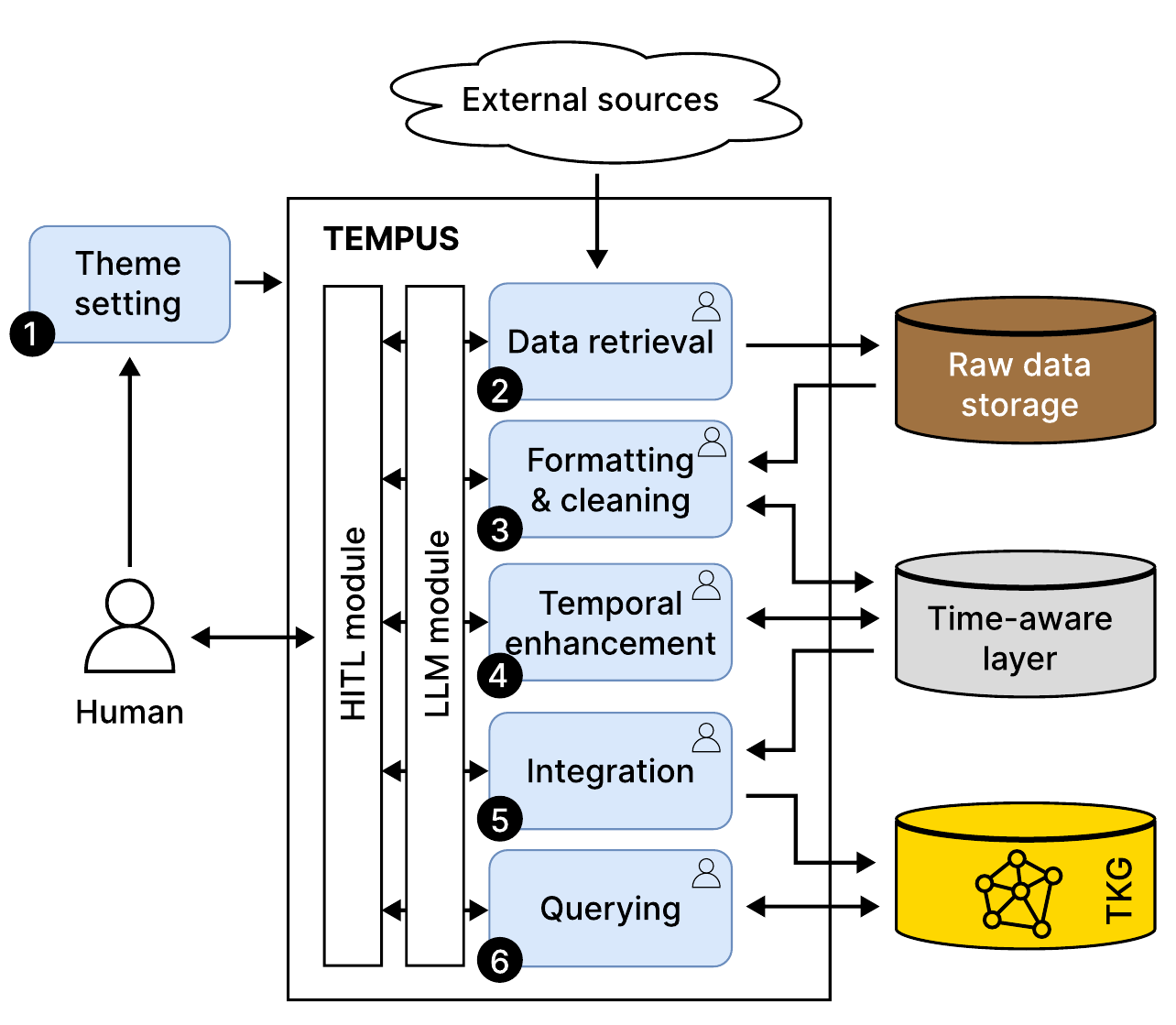}
    \caption{An architectural overview of TEMPUS.}
    \label{fig:tempus_overview}
\end{figure}

\Cref{fig:tempus_overview} shows the architecture of TEMPUS. It takes inspiration from the medallion architecture \cite{MEDALLIONARCHITECTURE}, which provides a clear separation of contexts: the bronze layer stores raw data, the silver layer stores refined and cleaned data, and the gold layer stores the final TKG, which is ultimately queryable.
In TEMPUS, the HITL is the interlink between the human and an LM ecosystem, composed of a main LLM module that coordinates the interaction among multiple SLM agents. The latter are fine-tuned SLMs, specialized for specific TKG management tasks and responsible for data manipulation operations on the storage units.

Concretely, the proposed workflow involves theme definition and schema refinement, 
followed by five task-specific SLM modules corresponding to steps 
\textcircled{2}--\textcircled{6} in \Cref{fig:tempus_overview}: data retrieval, 
formatting and cleaning, temporal enhancement, integration, and querying. 
HITL feedback can be incorporated throughout the workflow to inspect intermediate 
outputs, resolve ambiguities, and validate proposed changes when necessary.

\begin{itemize}

    \item \textbf{Theme definition:} 
    The process begins with the user defining a thematic focus or research question 
    \textcircled{1} that constrains the scope of the process. Through the HITL module, 
    the user may also provide initial domain-specific data to ground the system and 
    reduce ambiguity. Based on this input and the theme, the LLM module generates 
    or refines the schema, which can be iteratively improved through HITL feedback 
    to ensure its structural and conceptual validity.

    \item \textbf{Data retrieval:} 
    The data-retrieval SLM \textcircled{2} retrieves additional domain-relevant data 
    from available internal or external sources and stores it in the bronze layer 
    (raw data storage). Retrieval is guided by the defined theme and schema, ensuring 
    that the collected data aligns with the predefined entities and relationships. 
    HITL feedback can be used to inspect the relevance of retrieved information when 
    necessary.

    \item \textbf{Data formatting and cleaning:} 
    The formatting-and-cleaning SLM \textcircled{3} converts the retrieved data into 
    a tabular representation and performs cleaning operations, such as standardizing 
    formats, units, naming conventions, and representations. This enables systematic 
    validation, easier inspection, and compatibility with downstream processing. 
    HITL feedback can be incorporated when ambiguous transformations require human 
    judgment.

    \item \textbf{Temporal enhancement:} 
    The temporal-enhancement SLM \textcircled{4} assigns temporal properties to the 
    data by analysing both the provided and retrieved information. It identifies 
    timestamps or temporal intervals associated with concepts and relationships and 
    prepares them for representation in the TKG. If temporally inconsistent or 
    ambiguous information is detected, the SLM can flag the inconsistency and propose 
    possible resolutions, which can then be validated through HITL feedback before 
    integration.

    \item \textbf{Integration:} 
    The integration SLM \textcircled{5} integrates the validated and temporally 
    enhanced data into the TKG by mapping the processed entities, relationships, and 
    temporal properties to the graph structure. HITL feedback can be used to review 
    uncertain mappings or conflicts before they are committed to the graph.

    \item \textbf{Querying:} 
    The querying SLM \textcircled{6} provides access to the resulting queryable TKG 
    and supports time-aware queries and reasoning over the evolving graph. The graph 
    may be newly constructed or incrementally updated as new information becomes 
    available.

\end{itemize}





As one can see, the primary focus of this workflow is to validate nearly all steps with the assistance of humans. This straightforward validation process permits a more accurate and reliable flow, while the modular design ensures accessibility and inspection at every stage of the pipeline. Realising this vision introduces several research challenges.
\begin{enumerate}
    \item First, designing and merging schemas generated with LLM support raises issues of explainability, fairness and consistency, especially when multiple schema versions or heterogeneous data sources must be reconciled. Addressing this challenge requires schema refinement processes that expose design rationales to human reviewers and support structured comparison during schema evolution, for example through explicit HITL validation and schema version tracking.
    \item Second, enabling meaningful temporal reasoning over the resulting graph requires more than assigning timestamps, as temporal information may be incomplete or inconsistent across sources.
    \item Third, this framework would need qualitative temporal validation, for instance using Allen’s interval algebra \cite{Allen}, provides a promising mechanism for checking temporal relations and supporting expressive time-aware queries.
    \item Fourth, enabling an efficient cooperation within the multi-agent system requires extensive effort, from the careful fine-tuning of the SLM modules to the design of an effective orchestration protocol. This is a brand new research topic that has just started attracting interest from researchers and practitioners \cite{mo2025livemcpbench,nizar2025agentasagraphknowledgegraphbasedtool}.

    \item Fifth, the LLM module may seem simple at first but it has to orchestrate five SLMs and the human.  For this reason, the module could in practice be composed of multiple agents or tools, as seen in \cite{nizar2025agentasagraphknowledgegraphbasedtool}, to coordinate these interactions more efficiently.
\end{enumerate}

Addressing these challenges is essential for building TKG construction pipelines that are automated and scalable, yet transparent and trustworthy.

\section{Lessons Learned and Limitations}
\label{sec:lessons}
The ADBIS 2025 DCS represented a deliberately bold departure from the conventional doctoral-consortium model. Rather than concentrating primarily on the presentation and individual mentoring of pre-existing doctoral projects, the DCS experimented with a \emph{co-construction perspective}: early-career researchers were invited to temporarily move beyond the boundaries of their own doctoral topics and jointly formulate new research visions. The underlying ambition was to create a setting in which participants could experience research not only as an individual activity, but also as a process of collective problem formulation, negotiation, methodological reasoning, and scientific production. \\ \\
\noindent
{\bf 1.} A first lesson is that such co-construction is \emph{feasible}. Within a bounded period, all four groups were able to move from initially different research interests toward shared research visions. Three of these visions were subsequently developed into the scientific contributions reported in this paper. The sprint therefore combined three dimensions that are often addressed separately in doctoral training: \emph{learning how to conduct research}, \emph{producing a scientific contribution}, and \emph{learning how to construct that contribution collectively}. The courses and methodological activities provided conceptual resources, while the sprint required participants to mobilize, confront, and recombine them around a research problem.\\ \\
\noindent
{\bf 2.} A second lesson concerns the ability to identify and critically explore \emph{timely research opportunities}. The objective was not simply to select fashionable topics, but to develop the capacity to track emerging research directions: to recognize why a topic is attracting attention, identify what remains unresolved in the state of the art, and distinguish genuine research opportunities from technological trends. The resulting projects around LLM-assisted knowledge management, trustworthy clinical data processing, and policy-aware federated learning illustrate how emerging technologies can become starting points for identifying open methodological, technical, governance, and evaluation questions. The DCS experience suggests that exposing early-career researchers to this type of collective prospective reasoning can complement the deeper but necessarily narrower specialization developed through an individual doctoral project. \\ \\
\noindent
{\bf 3.} A third lesson concerns \emph{learning to collaborate across difference}. The groups brought together participants with different institutional affiliations, disciplinary and educational backgrounds, graduate-study levels, research experience, working cultures, and gender. Their diversity was therefore multidimensional and intersectional rather than exclusively disciplinary. Co-construction required participants to explain implicit assumptions, negotiate vocabulary, recognize complementary forms of expertise, distribute intellectual work, and construct a shared position without erasing differences. Diversity was consequently not treated as an attribute that would automatically improve research outcomes, but as a resource that required active articulation and facilitation.\\ \\
The DCS also created opportunities to experience collaboration across different levels of research seniority. Participants worked with peers at different stages of graduate study and interacted with experienced researchers acting as mentors and DCS coordinators. An important design principle was that mentoring should provide \emph{scaffolding without appropriation}: mentors could question novelty, point toward relevant literature, challenge feasibility and evaluation strategies, or encourage a group to pivot, while the formulation and intellectual ownership of the research proposition remained with the participants. Learning how to expose an emerging idea to criticism, respond to researchers with greater experience, defend or revise choices, and incorporate feedback without relinquishing ownership is itself an important component of becoming an independent researcher.\\ \\
\noindent
{\bf 4.} A fourth lesson emerged after the physical DCS ended. Co-construction requires \emph{time, continuity, and commitment}. The groups that accepted the invitation to further develop their projects and contribute to this paper continued working remotely through dedicated Slack channels, with a general channel supporting coordination of the joint manuscript. Transforming sprint ideas into paper contributions required participants to coordinate across institutions and geographical locations while simultaneously fulfilling doctoral, teaching, research, and other professional obligations. Maintaining momentum at a distance, negotiating deadlines, distributing writing tasks, and responding to successive rounds of feedback became part of the collaborative experience. Thus, an important lesson is that successful co-construction depends not only on intellectual complementarity but also on the less visible work of coordination, availability, responsibility, and sustained commitment.
%
\paragraph{Discussion and actions.} 
These observations must nevertheless be interpreted within the limitations of the 2025 edition. First, the DCS is reported as an experiential case rather than a controlled evaluation. Team composition was organizer-designed, and no comparison was conducted with self-selected groups, individually oriented consortia, or alternative mentoring configurations. Consequently, the experience cannot establish that the proposed organization is superior to other doctoral-consortium formats. Second, the short duration of the event necessarily limited the depth of literature analysis, prototyping, and empirical validation. The projects initially produced during the sprint should therefore be understood as research visions subsequently consolidated through continued collaboration rather than as systems demonstrated during the DCS itself. \\
Most importantly, the 2025 edition was not designed with instruments capable of systematically measuring the effects of the co-construction process. Although a survey collected participants' impressions of the DCS courses, no pre-/post-DCS instrument specifically assessed the Research Innovation Sprint, collaborative competencies, research self-efficacy, interdisciplinary attitudes, or changes in participants' perceptions before and after the experience. Informal feedback and interactions with participants were not systematically collected and coded and are therefore not used here as evidence of impact. Likewise, the production of four visions, continued group interactions, and the preparation of this joint paper constitute observable outputs of the process, but they cannot by themselves demonstrate broader effects on learning, belonging, scientific confidence, professional trajectories, or future collaboration.\\
This limitation provides perhaps the most important methodological lesson for future editions: \emph{the DCS itself must become an object of systematic study}. Future editions should integrate an evaluation protocol into the design of the school rather than introducing assessment retrospectively. A mixed-method approach could combine pre-/post-DCS questionnaires addressing collaborative research competencies, interdisciplinary attitudes, psychological safety, and research self-efficacy; structured observation of group interactions and mentoring sessions; short reflective or qualitative interviews immediately after the sprint; analysis of collaborative artefacts and their evolution; and follow-up after six to twelve months. Longitudinal assessment would be particularly valuable for determining whether relationships initiated during the DCS persist as joint research activities, submissions, publications, visits, projects, or other forms of scientific collaboration. \\
Accordingly, the principal claim supported by the 2025 experience is deliberately bounded: the DCS demonstrates the \emph{feasibility of creating a mentor-supported, intersectionally diverse environment in which early-career researchers can co-construct shared research visions and transform some of them into sustained scientific collaborations and a joint publication}. Whether this experience produces measurable and durable effects on participants' learning, confidence, sense of belonging, collaborative practices, or research careers remains an open empirical question. Addressing that question is a central objective for the design and evaluation of future DCS editions.
\section{Conclusions} \label{sec:conclusions} 

This paper reports on the ADBIS 2025 Doctoral Consortium School (DCS) and examines how a mentor-supported, collaboration-oriented format can complement more ``individual'' doctoral consortium models. Through structured work in mixed groups, participants collectively formulated four shared research visions, three of which were subsequently consolidated and are presented in this paper. This outcome provides concrete evidence that a short, intensively facilitated DCS can support the co-construction of research propositions across disciplinary, institutional, and career-stage differences. 
%

Beyond the DCS format itself, the three projects articulate a coherent research agenda for trustworthy, auditable, and governance-aware data and AI pipelines in high-stakes settings, where data are heterogeneous, incomplete, temporally evolving, and socially consequential. The first project addresses the gap between ``clinical correctness'' and ``social fairness'' in clinical AI by proposing a bias-aware, record-centric error-detection agent grounded through RAG over authoritative medical sources, in which each detected issue or proposed correction is accompanied by structured explanations and fairness diagnostics across patient and institutional subgroups. The second project shifts the focus from model behaviour to operational governance by proposing a policy-based middleware for federated learning in healthcare, where heterogeneous ``offers'' and ``demands'' concerning privacy, utility, infrastructure, and legal constraints are reconciled through hybrid reasoning---combining symbolic mechanisms and LLMs---and negotiation in order to manage the privacy--utility--efficiency trilemma. The third project, TEMPUS, addresses the inherently time-dependent nature of knowledge and the limitations of approaches in which temporal information remains peripheral. It proposes an end-to-end workflow combining LLM-assisted extraction, data cleaning and temporal enrichment with systematic human-in-the-loop validation for the construction and evolution of Temporal Knowledge Graphs from multiple sources, while keeping intermediate artifacts inspectable and correctable. 

Taken together, the three visions converge on a common position: data quality, temporal semantics, fairness, privacy, human oversight, and governance should be treated as coupled properties of the overall sociotechnical pipeline rather than as independent requirements added after system design. This convergence is itself a noteworthy outcome of the DCS process, since the projects emerged from groups working on distinct problems while progressively articulating compatible concerns around trustworthiness, accountability, and inspectability. 
The immediate research agenda is therefore to move from conceptual visions toward experimentally grounded contributions by: (i) developing small, reproducible prototypes for each project, with clearly defined datasets, evaluation metrics, baselines, and ablation studies; (ii) establishing shared benchmarking and documentation practices that make sociotechnical requirements operationally testable---for example, through bias-auditing outputs, explicit traceability between governance policies and learning parameters, and grounded evidence supporting generated corrections or recommendations; and (iii) validating the proposed approaches through realistic case studies in which human-in-the-loop mechanisms are evaluated as integral components of the systems rather than as peripheral safeguards.

\bibliographystyle{splncs03} 
\bibliography{refs}

\end{document}